\documentclass[conference]{IEEEtran}
\IEEEoverridecommandlockouts
\usepackage{cite}
\usepackage{amsmath,amssymb,amsfonts}
\usepackage{graphicx}
\usepackage{textcomp}
\usepackage{booktabs}
\usepackage{url}
\usepackage{xcolor}

\graphicspath{{figs/}}

\begin{document}

\title{Hyperparameter and Compression Optimization to Find Lightweight Multi-Task Models with a Classical Computer Vision Front End for Edge AI Defect Detection in Industrial Kit Assemblies}

\author{\IEEEauthorblockN{Abdul Kareem Ansari}
\IEEEauthorblockA{\textit{Department of Mathematics and Computer Science} \\
\textit{Lawrence Technological University}\\
Southfield, MI, USA\\
aansari@ltu.edu}
\and
\IEEEauthorblockN{Chan-Jin Chung}
\IEEEauthorblockA{\textit{Department of Mathematics and Computer Science} \\
\textit{Lawrence Technological University}\\
Southfield, MI, USA\\
cchung@ltu.edu}
}

\maketitle

\begin{abstract}
Kit verification asks whether every slot of a tray holds its part and, for some parts, whether the part is the right way up. This paper presents a system that answers both from one overhead photograph on a Raspberry Pi 5 CPU with no accelerator. A classical computer vision front end with no learned parameters segments the tray by color, rectifies it and cuts out 26 slot images. A single multi-task convolutional network then classifies presence for all 26 slots and orientation for six. The network was trained on 24,844 labeled slot images with a masked loss, since 71.2\% carry no orientation label. Eight hyperparameters were optimized with random search, Hyperband and Bayesian optimization, and the models were compressed by post-training quantization, pruning, weight clustering and quantization-aware training. The selected network has 28,815 parameters against 115,684 for a hand-designed baseline, occupies 48.1~KB after dynamic-range quantization, matches the baseline's 100\% held-out accuracy and inspects a kit in 91~ms against 168~ms. On 120 physically staged kits it made no error and the baseline failed six: the baseline's error-free range of decision thresholds was 0.032 wide, against 0.979. Three further results are reported. The default Keras loss reduction scales the loss weight of a masked task by its labeled fraction. Retraining one configuration unchanged moved its validation loss by a median factor of 1.89, a spread that covers every difference found between the three search strategies. A depthwise-separable model ran slower than a standard one with 4.5 times the arithmetic. Held-out accuracy alone was insufficient evidence of readiness to deploy.
\end{abstract}


\section{Introduction}
A kit is a tray of parts issued as one unit, and it is correct only if every slot holds the right part, the right way up. The check is usually done by an operator at the end of a work cycle, and reviews of industrial inspection report error rates of 20\% to 30\% as common for tasks of realistic complexity \cite{see2012}. Two kinds of fault matter. A part can be absent, or it can be present but inverted, which is harder to see because an inverted part still fills its slot.

An inspection station could send each photograph to a server, but latency, connectivity and cost per station argue for computing at the edge \cite{shi2016}. That places the whole computation on a single-board computer with no accelerator, and it makes the size and latency of the model a primary design concern.

Published assembly and kit inspection systems locate parts with a learned detector or segmenter \cite{mazzetto2020,basamakis2022,huang2019}, and none of them reports an inference time on a named device. In a kit with molded slots the part positions do not vary, so the fixed geometry of the tray can replace the detector. The system in this paper has two stages built on that observation. A classical computer vision front end answers where each part is, and a small multi-task network answers what each slot contains.

The work had three goals: find the smallest network that still does the job, run it in real time on a single-board computer, and establish by physical testing whether it is ready to use. The contributions are as follows.
\begin{itemize}
\item A two-stage system whose selected network has 28,815 parameters, occupies 48.1~KB and inspects a 26-slot kit in 91~ms on a Raspberry Pi 5 CPU.
\item A correction for masked multi-task losses in Keras, whose default reduction silently scales the loss weight of a partially labeled task.
\item A measured noise floor for hyperparameter search, and an initialization threshold below which Bayesian optimization in Keras Tuner is random search.
\item Latency measurements showing that parameter count is a poor proxy for cost and that depthwise separable convolutions were slower than standard ones.
\item An acceptance test on 120 physically staged kits, with a decision-margin analysis in which four models of identical held-out accuracy differ thirtyfold in usable threshold range.
\end{itemize}
None of the individual techniques is new; the contribution is their integration and the measurements taken at each stage. The paper is based on the first author's thesis \cite{ansari2026thesis}, and an earlier version of the system, which classified the whole kit with one large network, was presented in \cite{ansari2026poster}.

\section{Related Work}
Random search \cite{bergstra2012}, Bayesian optimization with a Gaussian-process surrogate \cite{snoek2012} and Hyperband \cite{li2018hyperband} are the three search strategies compared here, in their Keras Tuner implementations \cite{kerastuner}. Such comparisons are often made from single runs, although the variance from initialization can be as large as the differences reported \cite{bouthillier2021}.

Integer quantization \cite{jacob2018}, pruning and weight clustering are established. Zhu and Gupta \cite{zhu2018} found that large sparse models outperform small dense ones, while Liu \textit{et al.} \cite{liu2019} argue that the value of pruning lies in the architecture it finds. Blalock \textit{et al.} \cite{blalock2020} recommend reporting results across a range of compression ratios, as Section~\ref{sec:tfmot} does.

The network here shares a trunk between task-specific heads \cite{caruana1997}. When not every sample carries a label for every task, each task's loss is computed only over its labeled samples \cite{kokkinos2017}. MobileNets \cite{howard2017} use depthwise separable convolutions to reduce arithmetic, and hardware-aware design holds that efficiency should be judged by speed on the target device, because operation counts ignore memory access cost \cite{ma2018}.

D'Amour \textit{et al.} \cite{damour2022} call a training pipeline underspecified when it returns many models that score equally on held-out data and behave differently in deployment, which is the pattern found in Section~\ref{sec:accept}.

\section{System}
\subsection{Task and Hardware}
The kit is a molded purple tray holding 26 parts in fixed positions, labeled p1 to p26. Presence is decided for all 26 slots. Orientation is decided for six slots, p1 to p6, where it is both visible from above and meaningful. A kit passes only if all 32 decisions are correct. Foreign objects, partially inserted parts and damaged parts are outside the design and are not detected.

\begin{figure}[t]
\centerline{\includegraphics[width=0.84\columnwidth]{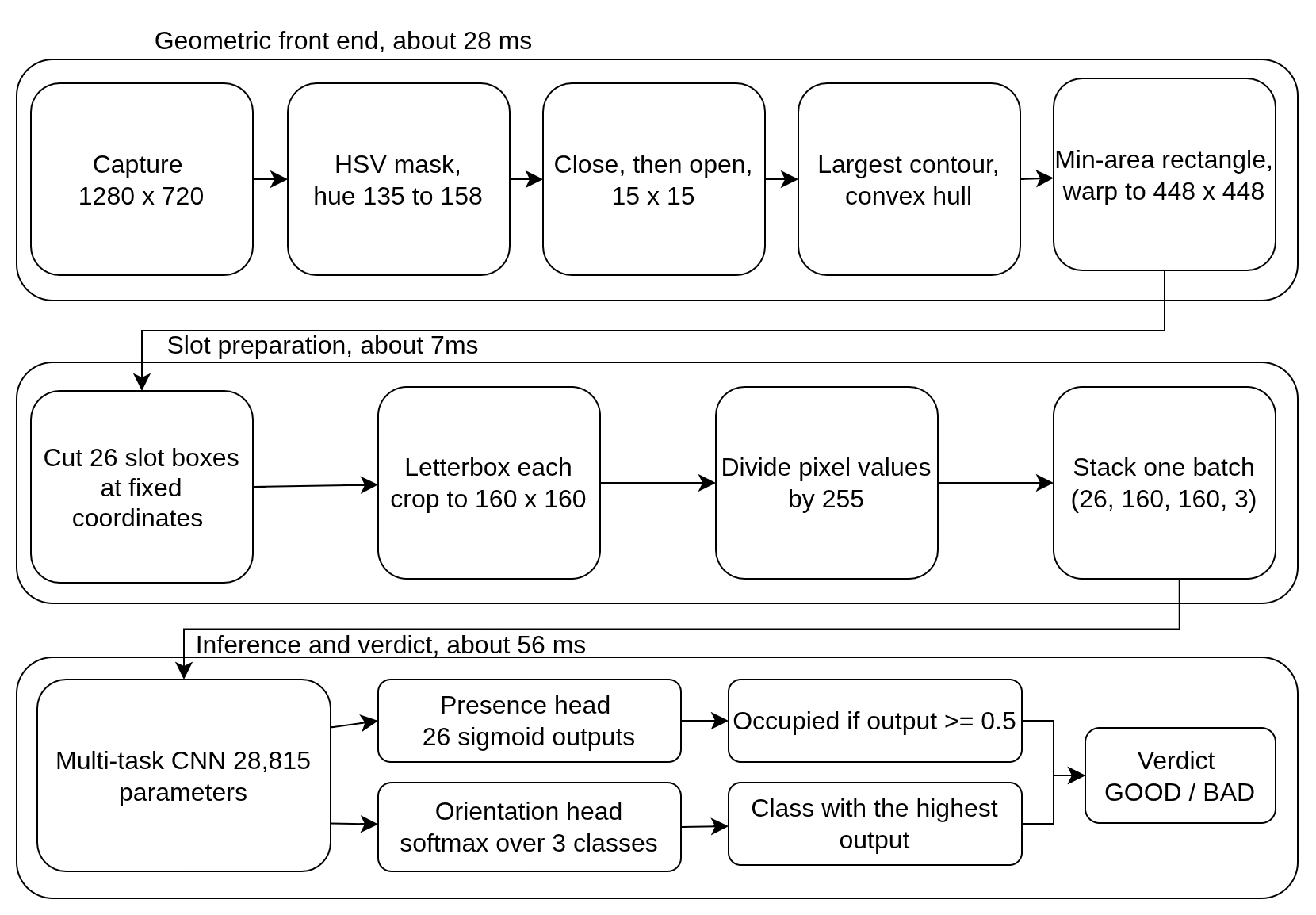}}
\caption{Pipeline from captured frame to verdict. The front end and slot preparation take about 35~ms of the 91~ms per kit.}
\label{fig:pipeline}
\end{figure}

Photographs are taken with a USB webcam at $1280 \times 720$, mounted close to normal to the bench. Inference runs on a Raspberry Pi 5 with 2~GB of RAM under LiteRT \cite{litert} with the XNNPACK delegate \cite{xnnpack} and four threads. The batch dimension is fixed at 26, so one kit is one inference call (Fig.~\ref{fig:pipeline}).

\subsection{Classical Computer Vision Front End}
\begin{figure}[t]
\centerline{\includegraphics[width=\columnwidth]{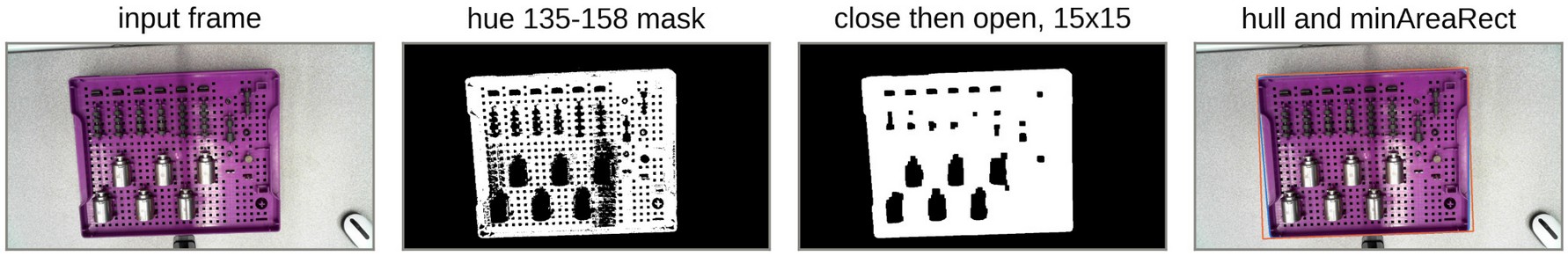}}
\caption{Segmentation stages: input frame, hue mask, cleaned mask, and the tray hull with its fitted rectangle.}
\label{fig:seg}
\end{figure}

The front end uses OpenCV \cite{bradski2000} and has no learned parameters. The frame is converted to HSV and thresholded on hue between 135 and 158, which selects the tray. The mask is cleaned by morphological closing and then opening with a $15 \times 15$ kernel. The largest contour \cite{suzuki1985} is taken as the tray and replaced by its convex hull. A minimum-area rotated rectangle is fitted to the hull and warped to a $448 \times 448$ canonical view (Fig.~\ref{fig:seg}). Because the source is a rotated rectangle, the transform is affine in effect. It corrects translation, rotation and scale, and it does not correct perspective from camera tilt.

In the canonical view each slot is a fixed rectangle, measured once by hand. Each crop is letterboxed to $160 \times 160$ and divided by 255. This stage takes about 28~ms for segmentation and 7~ms for slot preparation, and it is identical for every model compared. Its constants were set once, so the optimization reported below concerns the network alone. If the tray is not found, the system returns no verdict.

\subsection{Dataset}
The dataset holds 1,194 photographs of kits staged into planned configurations. A full-kit collection of 884 photographs covers 78 configurations under three lighting conditions, and a second collection of 310 photographs records only the six orientation slots. Together they give 24,844 labeled slot images, of which 20,900 are occupied and 3,944 are empty. Orientation labels exist for 7,164 slot images (5,660 correct, 1,044 empty and 460 upside down), so 71.2\% of the samples carry no orientation label.

The data were split 70/15/15 by photograph, so all slots of one photograph fall in the same partition. This gives 835, 179 and 180 photographs and 17,370, 3,734 and 3,740 slot images for training, validation and test. Intersection checks between the partitions returned empty.

\subsection{Multi-Task Network}
\begin{figure}[t]
\centerline{\includegraphics[width=0.95\columnwidth]{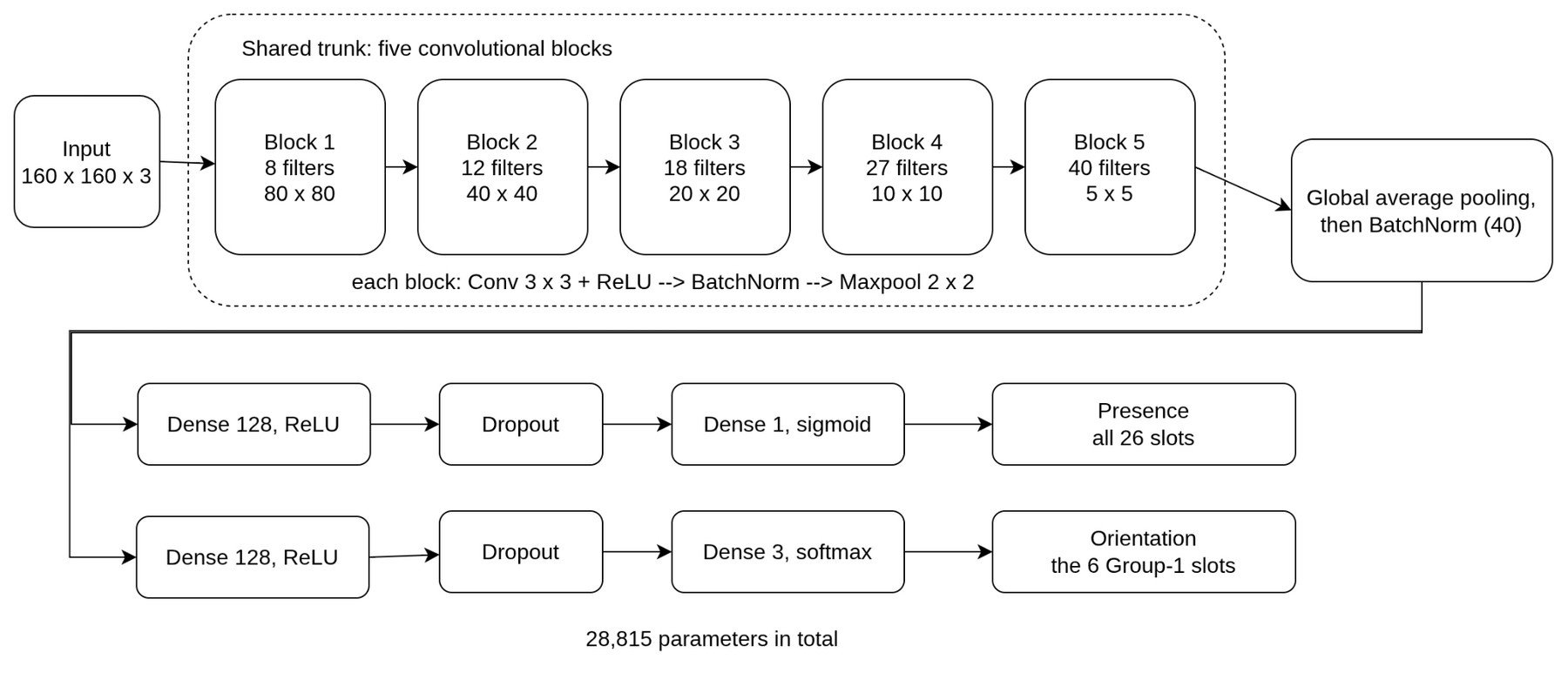}}
\caption{Architecture of the selected network: a shared trunk of five convolutional blocks and two heads.}
\label{fig:arch}
\end{figure}

One network answers both questions (Fig.~\ref{fig:arch}). The trunk is a stack of blocks, each a $3 \times 3$ convolution with ReLU, batch normalization and $2 \times 2$ max pooling, followed by global average pooling. Each of the two heads has one dense layer with ReLU and dropout. The presence head ends in a sigmoid unit, and the orientation head in a softmax over the classes empty, correct and upside down. A slot is called occupied when the presence output is at least the threshold $\tau = 0.5$.

\subsection{Masked Loss and Its Correction}
\label{sec:loss}
The training loss is $\mathcal{L} = \mathcal{L}_{\mathrm{pres}} + \omega\,\mathcal{L}_{\mathrm{ori}}$, where $\omega$ is the orientation loss weight. Rows without an orientation label are masked with a sample weight $m_i \in \{0, 1\}$. For a batch of $B$ samples of which $B_{\mathrm{lab}}$ are labeled, with per-sample orientation loss $\ell_i$, the loss intended and the loss Keras computes under its default reduction are
\begin{equation}
\mathcal{L}_{\mathrm{ori}}^{\mathrm{intended}} = \frac{1}{B_{\mathrm{lab}}}\sum_{i=1}^{B} m_i \ell_i,
\qquad
\mathcal{L}_{\mathrm{ori}}^{\mathrm{Keras}} = \frac{1}{B}\sum_{i=1}^{B} m_i \ell_i .
\label{eq:loss}
\end{equation}
The default divides by the full batch size and not by the number of labeled rows. Over the dataset the two differ by the labeled fraction, $7{,}164/24{,}844 = 0.2884$, so a declared weight $\omega$ trains at $0.2884\,\omega$. A search space that declares $\omega$ from 1.0 to 8.0 then explores 0.288 to 2.31, and nothing in the training output reveals it. The correction follows from the label counts and needs no tuning:
\begin{equation}
\lambda = \frac{N_{\mathrm{total}}}{N_{\mathrm{labeled}}} = \frac{24{,}844}{7{,}164} = 3.4679 .
\label{eq:lambda}
\end{equation}
It is applied as a multiplier on the orientation sample weights and is exact in expectation over the dataset.

In an eight-epoch ablation with the same network and seed, applying $\lambda$ lowered the orientation loss 46-fold, from 0.02278 to 0.00049, and raised orientation accuracy from 99.07\% to 100\%, while presence accuracy fell from 91.6\% to 85.9\%. The correction therefore moves capacity between the heads, as a loss weight should. It is not a free improvement; it makes the declared hyperparameter mean what it says. Keras also applies sample weights to \texttt{weighted\_metrics} but not to plain \texttt{metrics}, so the accuracy of a masked task must be registered under the former.

\subsection{Training}
All four models reported below were trained with the same procedure in TensorFlow and Keras: Adam \cite{kingma2015}, batch size 64, at most 40 epochs, early stopping on validation loss with patience 6, and learning-rate halving on plateau with patience 3. The orientation sample weights were multiplied by $\lambda$. No data augmentation was applied.

\section{Search and Compression}
\subsection{Search Space and Strategies}
Table~\ref{tab:space} lists the eight hyperparameters. The seven discrete ones give 10,800 configurations, over which the learning rate varies continuously. The objective was validation loss. Random search, Hyperband and Gaussian-process Bayesian optimization searched the same space.

\begin{table}[t]
\caption{The Eight Hyperparameters That Were Searched}
\label{tab:space}
\centering
\footnotesize
\begin{tabular}{@{}ll@{}}
\toprule
Hyperparameter & Values searched \\
\midrule
Convolutional blocks & 3, 4, 5 \\
Filters in the first block & 8, 16, 24, 32 \\
Filter multiplier per block & 1.5, 2.0 \\
Convolution type & standard, depthwise separable \\
Units in each head & 32, 64, 128 \\
Dropout rate & 0.1 to 0.5, step 0.1 \\
Orientation loss weight $\omega$ & 1.0 to 8.0, step 0.5 \\
Learning rate & $10^{-4}$ to $3 \times 10^{-3}$, log scale \\
\bottomrule
\end{tabular}
\end{table}

\subsection{The Strategies Could Not Be Separated}
\label{sec:search}
The strategies were compared in three seed blocks. Within a block all three received the same seed, and epoch budgets were matched in two of the three blocks. Random and Bayesian search turned out to sample identical hyperparameters within each block, so 52 configurations were trained twice with nothing changed except the weight initialization. For validation losses $L_A$ and $L_B$ of such a pair, let
\begin{equation}
\rho = \frac{\max(L_A, L_B)}{\min(L_A, L_B)} .
\label{eq:rho}
\end{equation}
Over the 52 pairs the median of $\rho$ was 1.89, the 90th percentile 4.11 and the maximum 32.75. The best losses of the three strategies differed within the blocks by factors of 1.4, 7.9 and 3.4, and the ordering changed from block to block. These gaps lie inside the range that retraining alone produces, so the strategies cannot be separated at these budgets.

Part of the overlap is mechanical. The Bayesian optimizer in Keras Tuner draws $\max(3d, 3)$ random points before it fits its surrogate, where $d$ is the number of hyperparameters. That is 24 trials for this space. At 11 and 6 trials per block no surrogate was ever fitted. A 30-trial run confirmed the threshold: the two strategies sampled identical configurations for trials 0 to 23 and diverged at trial 24. A search run below this budget with the parameter left at its default is random search under another name. The search that produced the selected model had set the parameter to 5, so that model was proposed by a fitted surrogate.

In the 30-trial run the six surrogate-guided trials improved the best loss by 0.05\% and proposed models 3.25 times larger at the median. The objective contained no size term, so the surrogate moved away from small models. A small model is not obtained by running a single-objective search harder.

\subsection{The Four Models}
Four models are carried forward (Table~\ref{tab:models}). Baseline was designed by hand before any search and has four blocks of 16 to 128 filters. Hyper-Sep is the best trial of the Hyperband search and uses depthwise separable convolutions after its first block. Bayes-Std, from the Bayesian search, has five blocks of 8, 12, 18, 27 and 40 standard-convolution filters and 128-unit heads. Hyperband-min is the smallest Hyperband trial that reached 100\% validation accuracy on both tasks. The three searched models were retrained to convergence after selection.

\begin{table}[t]
\caption{The Four Models: Size and Speed on the Raspberry Pi 5}
\label{tab:models}
\centering
\footnotesize
\setlength{\tabcolsep}{3.5pt}
\begin{tabular}{@{}lrrrrr@{}}
\toprule
Model & Param. & Size & MACs & Infer. & Per kit \\
 & & (KB) & ($10^6$) & (ms) & (ms) \\
\midrule
Baseline & 115,684 & 130.1 & 2,588.3 & 132.7 & 168 \\
Hyper-Sep & 57,350 & 87.6 & 1,176.5 & 228.3 & 263 \\
Bayes-Std (selected) & 28,815 & 48.1 & 439.5 & 56.3 & 91 \\
Hyperband-min & 15,515 & 33.2 & 414.1 & 56.4 & 91 \\
\bottomrule
\end{tabular}
\par\vspace{3pt}
\parbox{\columnwidth}{\footnotesize Size is the dynamic-range quantized file. MACs are multiply-accumulate operations per kit. All four models score 100\% on both tasks on the held-out test set.}
\end{table}

\subsection{Post-Training Quantization}
Six LiteRT quantization modes were evaluated on Baseline and Bayes-Std. Dynamic-range quantization, which stores weights as 8-bit integers, gave the smallest file for both: 130.1~KB against 457.4~KB in float32 for Baseline, and 48.1~KB against 121.0~KB for Bayes-Std. Held-out accuracy stayed at or above 99.97\% in every mode. In the dynamic-range mode, which was deployed, all four models read every slot of all 180 held-out photographs correctly, so held-out accuracy does not separate them.

\subsection{Training-Time Compression}
\label{sec:tfmot}
Pruning, weight clustering, quantization-aware training and their collaborative combinations \cite{tfmot2021} were applied until accuracy failed (Table~\ref{tab:compress}). These experiments ran in the Keras~2 environment that the toolkit requires, on rebuilt models of 114,932 and 15,342 parameters, which are near relatives of the deployed ones. Sizes are gzipped, because pruning and clustering only save bytes after entropy coding.

\begin{table}[t]
\caption{Training-Time Compression (Gzipped Size)}
\label{tab:compress}
\centering
\footnotesize
\setlength{\tabcolsep}{4pt}
\begin{tabular}{@{}llrr@{}}
\toprule
Model & Compression & Size & Kits correct \\
 & & (KB) & (of 133) \\
\midrule
Reference & Dynamic range only & 112.1 & 133 \\
Reference & Clustering, 8 clusters & 55.1 & 133 \\
Reference & Pruning, 80\% & 43.1 & 133 \\
Reference & PCQAT, 80\%, 4 clusters & 31.4 & 133 \\
Searched & Dynamic range only & 23.3 & 133 \\
Searched & PCQAT, 50\%, 8 clusters & 11.5 & 133 \\
Searched & Pruning, 80\% & 10.8 & 125 \\
\bottomrule
\end{tabular}
\par\vspace{3pt}
\parbox{\columnwidth}{\footnotesize PCQAT is pruning, then clustering, then quantization-aware training that preserves both.}
\end{table}

The chain reaches 11.5~KB with no held-out error on either task, 9.7 times smaller than the reference. Pruning the same searched model to 80\% without the collaborative step reaches 10.8~KB and fails 8 of 133 kits. The searched dense model at 23.3~KB is smaller than the reference under its strongest working compression, 31.4~KB. On this task, searching for a small network did better than compressing a large one, which agrees with \cite{liu2019} and not with \cite{zhu2018}. The 11.5~KB model was not put on the device.

\section{Latency on the Device}
\label{sec:latency}
Each model was timed alone in its own process, with 30 invocations after 5 warm-up invocations, repeated three times. The spread across repetitions was under 0.5\%. Keeping several models loaded in one process inflated the figures by 15\% to 29\%, so those were discarded. Table~\ref{tab:models} gives the medians.

\begin{figure}[t]
\centerline{\includegraphics[width=0.78\columnwidth]{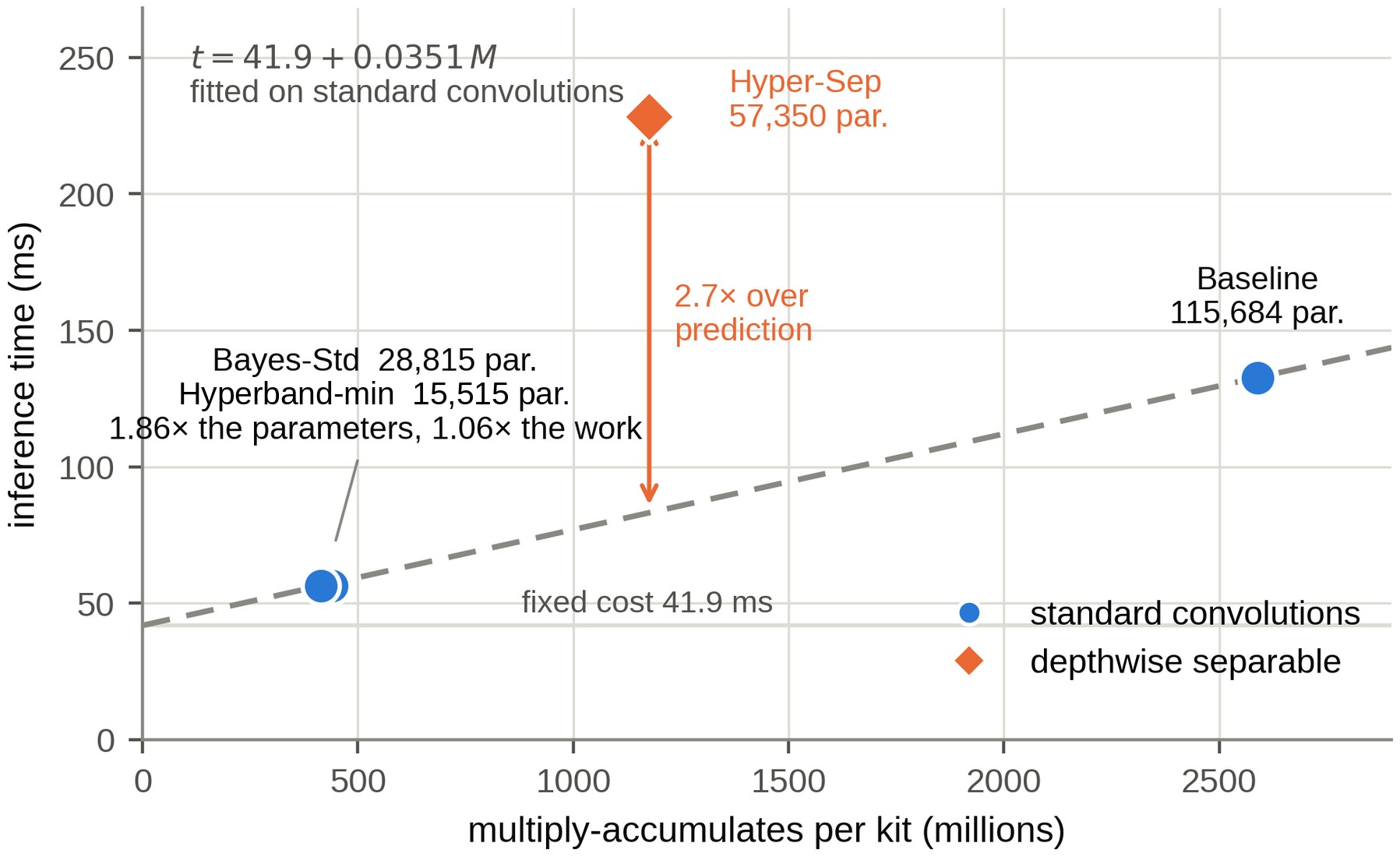}}
\caption{Inference time against operation count. The line passes through the standard-convolution models; the depthwise-separable model lies 2.7 times above it.}
\label{fig:latency}
\end{figure}

\textit{Parameter count is a poor proxy for cost.} Bayes-Std and Hyperband-min differ 1.86-fold in parameters and only 1.06-fold in operations, and they take the same time. A line through the two extreme standard-convolution models,
\begin{equation}
t_{\mathrm{inf}} = 41.9 + 0.0351\,M \ \text{ms},
\label{eq:line}
\end{equation}
where $M$ is millions of multiply-accumulates per kit, predicts Bayes-Std within 1.8\% (Fig.~\ref{fig:latency}). Three models cannot validate a line, but on this reading about 42~ms of every inference is fixed cost, so compressing the selected model further would buy storage and not speed.

\textit{Depthwise separable convolutions were slower.} Hyper-Sep has half the parameters of Baseline and is the slowest model, at 2.7 times the prediction of \eqref{eq:line}. Converting it to float32 changed its time by 0.3\%, so quantization is not the cause. In a controlled ablation the same topology was built twice with only the convolution type changed. The standard variant (297,122 parameters, 5,307.1 million operations) ran in 163.8~ms, and the separable variant (57,350 parameters, 1,176.5 million operations) in 171.4~ms. The variant with 4.5 times the arithmetic was 4.6\% faster. The likely cause is memory traffic, which operation counts ignore \cite{ma2018}.

\textit{The speed benefit of quantization depends on the architecture.} Dynamic-range quantization made Baseline 1.11 times faster than float32 and Hyper-Sep no faster, which is consistent with the operators the delegate accelerates in that mode \cite{kelly2024}.

\section{Acceptance Testing}
\label{sec:accept}
\subsection{Protocol}
To test the system end to end, physical kits were staged and the deployed system's verdicts were recorded. Cases were produced by a seeded generator and stratified by fault family: nominal kits, one to five missing parts, single and multiple inversions, combined faults, and trays displaced or rotated. A tester staged each kit from a printed instruction with no access to model outputs. Three runs staged 137 kits. Six were fault-free controls, nine tested conditions outside the design, and two could not be staged as written, leaving 120 scored kits.

The runner captured a new frame for each model, so the four models did not judge the same photograph. Because every frame had been saved, all of them were replayed offline through all four models with the deployed inspection code. This gives 484 scored frames per model. A kit counts as a failure for a model if any of its frames is read incorrectly. The replay analysis was designed after the live results were seen.

\subsection{Results}
\begin{figure}[t]
\centerline{\includegraphics[width=0.92\columnwidth]{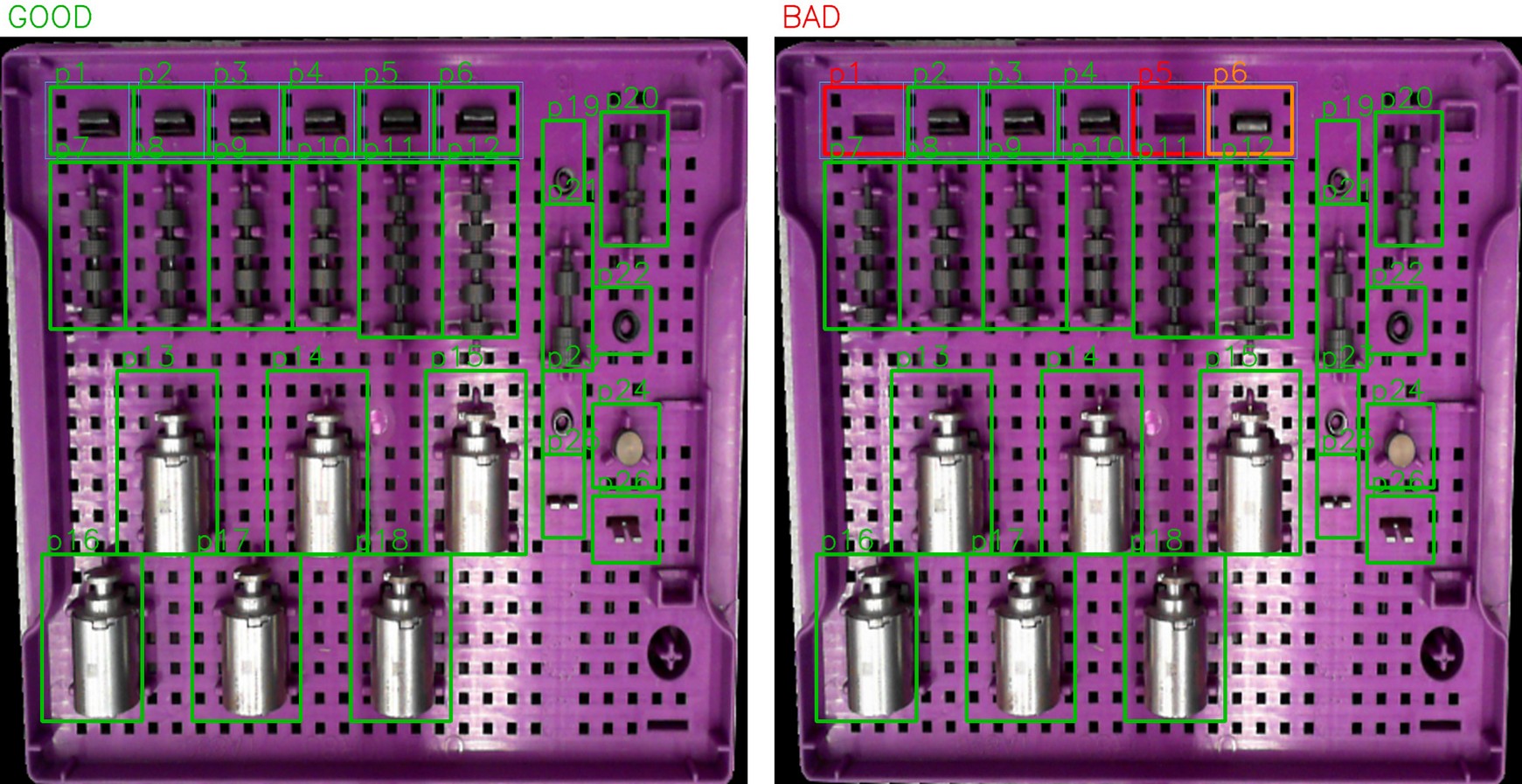}}
\caption{Annotated inspection output for one passing and one failing kit.}
\label{fig:output}
\end{figure}

Table~\ref{tab:accept} gives the results, and Fig.~\ref{fig:output} shows the annotated output for one passing and one failing kit. Bayes-Std returned no incorrect verdict on any frame in any run. Baseline judged four kits wrongly in the live test and six in the replay. Fisher's exact test for Bayes-Std against Baseline gives $p = 0.12$ on the live counts and $p = 0.029$ on the replay counts. Against the other two searched models the difference is not significant ($p = 0.50$). By the rule of three \cite{hanley1983}, zero failures in 120 kits bounds the true failure rate at about 2.5\% with 95\% confidence. All four models returned correct verdicts on the five scored control kits.

\begin{table}[t]
\caption{Acceptance Results on 120 Staged Kits at $\tau = 0.5$}
\label{tab:accept}
\centering
\footnotesize
\setlength{\tabcolsep}{3pt}
\begin{tabular}{@{}lrrrrrrl@{}}
\toprule
 & \multicolumn{2}{c}{Kits wrong} & Frames & \multicolumn{3}{c}{Error-free band} & Slot \\
\cmidrule(lr){2-3}\cmidrule(lr){5-7}
Model & Live & Replay & wrong & $a$ & $b$ & $w$ & at fault \\
\midrule
Baseline & 4 & 6 & 14 & 0.9683 & 0.9999 & 0.032 & p16 \\
Hyper-Sep & 1 & 2 & 3 & 0.5714 & 0.9997 & 0.428 & p22 \\
Bayes-Std & 0 & 0 & 0 & 0.0072 & 0.9858 & 0.979 & none \\
Hyperband-min & 1 & 2 & 6 & 0.0137 & 0.9996 & 0.986 & p2 \\
\bottomrule
\end{tabular}
\par\vspace{3pt}
\parbox{\columnwidth}{\footnotesize Frames wrong is out of 484 replayed frames. The band $(a, b]$ holds the presence thresholds with no error, and $w = b - a$. One of Baseline's 14 frames fails at slot p7. Hyperband-min's errors are orientation errors.}
\end{table}

Each model's errors fall on one slot, and the slot differs between models, which locates the weakness in the trained weights and not in the kit or the pipeline.

\subsection{Decision Margin}
For one model, let $R_0$ be the presence outputs on all slots staged empty and $R_1$ those on all slots staged occupied. With
\begin{equation}
a = \max R_0, \qquad b = \min R_1,
\label{eq:band}
\end{equation}
every presence decision is correct exactly when $a < \tau \le b$. The width $w = b - a$ is the decision margin.

\begin{figure}[t]
\centerline{\includegraphics[width=0.9\columnwidth]{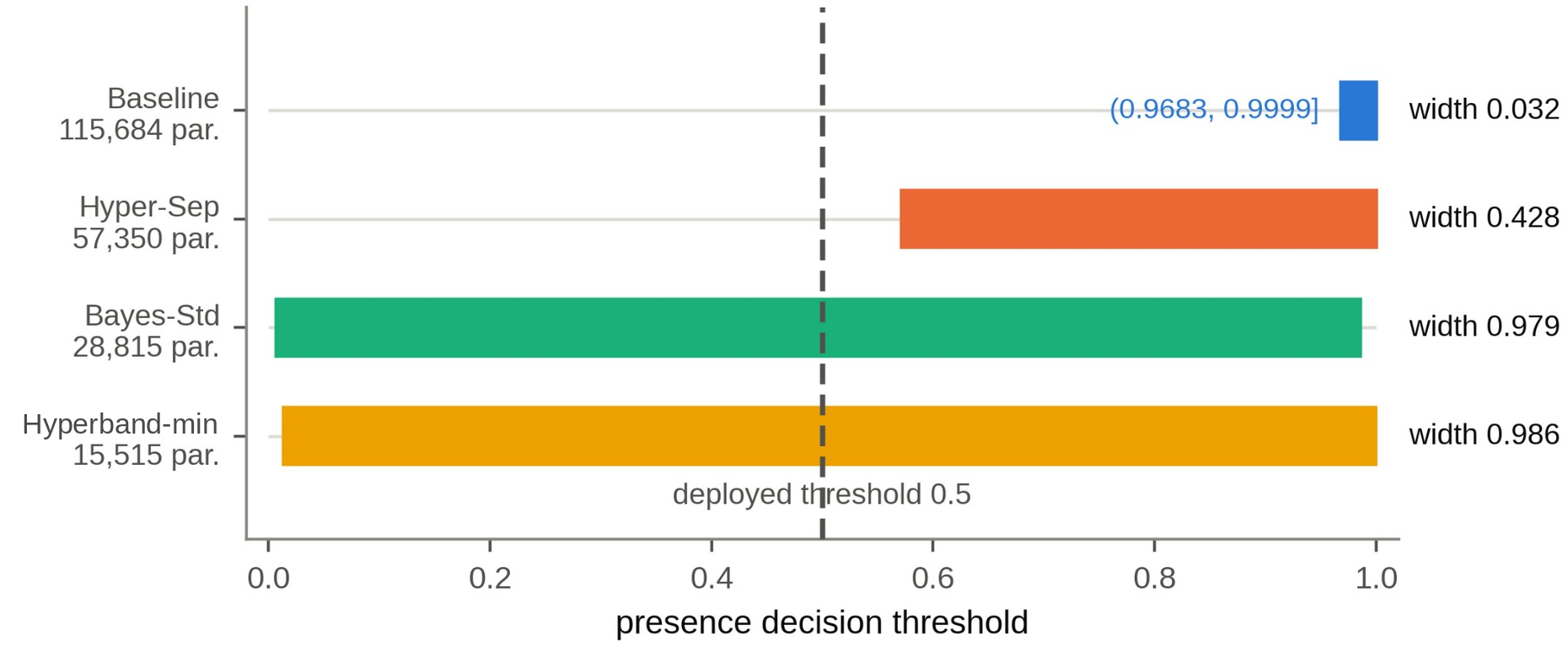}}
\caption{Range of presence thresholds with no error for each model, with the deployed threshold marked.}
\label{fig:bands}
\end{figure}

For all four models $a < b$, so every model places every empty slot below every occupied slot on all 484 frames. What differs is the width and position of the band (Table~\ref{tab:accept} and Fig.~\ref{fig:bands}). Baseline's band is 0.032 wide and excludes the deployed threshold of 0.5. That accounts for all fourteen of its frame-level failures, and at $\tau = 0.99$ it is perfect. Slot p16 shows the pattern: when staged empty it read between 0.1367 and 0.9683 over 24 frames, and when occupied it read 1.0000 in all 496. The two ranges do not overlap, but more than half of the empty readings lie above 0.5.

The band moved between the photographs and the bench. On the held-out photographs Baseline's band was 0.0005 to 0.8658, which contains 0.5, so a perfect held-out score gave no warning. An aggregate figure hides it as well: Baseline's slot accuracy in the replay is 99.89\%. Bayes-Std holds a band of 0.979 on the staged kits and its held-out band also contains 0.5. Hyperband-min's six failures are orientation errors at slot p2, decided by a softmax with no threshold to move. Bayes-Std is the only model whose operating point sits well inside its usable range for both tasks, which is why it is selected.

\section{Discussion and Limitations}
One model, Bayes-Std, meets all three goals. The searched models are different networks and not the baseline made smaller: the search found shapes that fit the task, and quantization made the chosen shape small enough to ship.

The results have limits. They come from one bench, one camera, one kit type, one operator and one illumination condition in acceptance testing. The color segmentation depends on a hue window calibrated to this tray. The threshold of 0.5 was never calibrated, and the bands were measured on the same frames they describe. Each architecture was trained once, so with the retraining variation of Section~\ref{sec:search} the margins cannot yet be attributed to the architectures. The training-time compression ran on related models that were not deployed, and no standard small architecture was evaluated as an external baseline. Future work should choose the threshold from freshly staged captures, retrain each architecture several times and report the band of each instance, and add a latency term measured on the device to the search objective.

\section{Conclusion}
A classical computer vision front end and a 28,815-parameter multi-task network verify a 26-slot kit in 91~ms on a Raspberry Pi 5 CPU, with a 48.1~KB model file and no error on 120 physically staged kits. Three assumptions failed when measured: a masked loss weight did not mean what it declared, three search strategies were indistinguishable from retraining noise, and a model with a quarter of the arithmetic ran slower. Four models with identical held-out accuracy differed thirtyfold in decision margin, and only testing on physically staged kits showed it. For a system that passes or fails an assembly on many per-slot decisions, the margin of each model should be reported with its accuracy.

\section*{Acknowledgment}
The kits were provided by Jay Shop Inc. The authors thank Dr. Lay Ong Knoerr, who arranged for the kits, and Dr. Vijay John and Dr. Yash Patel for their comments on the thesis on which this paper is based. The work was carried out in the Computer Science robotics laboratory of Lawrence Technological University. This work used in part the Bridges-2 GPU system at the Pittsburgh Supercomputing Center (PSC), which is supported by the NSF.

\section*{Disclosure of AI Use}
Generative AI assistants, including Claude (Anthropic), were used in this work in two ways. First, they assisted in writing, debugging and documenting the training, analysis and deployment code. Second, they were used to draft and edit the text of all sections of this paper from the first author's thesis and to check its numbers against the thesis. The system design, data collection, experiments, physical testing and interpretation of the results are the authors' own. No figure was generated by AI. The authors reviewed all content and take full responsibility for it.

\bibliographystyle{IEEEtran}
\bibliography{refs}

\end{document}